\documentclass{article}
\usepackage{spconf,amsmath,graphicx, bm, upgreek, amsfonts, lipsum, mathtools, cite, booktabs,array,xcolor, multirow,url, siunitx}
\usepackage[colorlinks=true, urlcolor=blue, citecolor=black, linkcolor=black]{hyperref}
\def\ninept{\def\baselinestretch{0.98}\let\normalsize\small\normalsize}

\newcommand{\header}[1]{\vskip 0.1cm \noindent{\bf #1}} 

\title{\vspace{5pt}Bringing Wireless Lookahead to Open-Ear Active Noise Control}
\name{Freddy Yifei Liu, Kuang Yuan, Justin Chan, Swarun Kumar}
\address{Carnegie Mellon University, Pittsburgh, PA, USA}
\begin{document}
\ninept
\maketitle
\begin{abstract}
Wireless reference microphones provide acoustic lookahead that enables active noise control (ANC) systems to cancel higher-frequency and less predictable noise. However, bringing these gains to open-ear wearables such as smart glasses is challenging because they lack an error microphone for online adaptation. Instead, they rely on open-loop neural networks that must generalize across arbitrary wireless placements. Here, we present a system that brings the gains of wireless references to open-ear ANC. We first design our neural network to estimate the signal at the ear using microphones on the wearable's frame alone. Then, this estimate and the reference signals are used to compute the control filters with a causal Wiener solve. Because the wireless microphone is not an input to the network, the model is invariant to its placement by construction. We show the network can be optimized end to end by backpropagating through the solve. Our evaluation shows that this approach outperforms directly predicting control filters by \qty{9.7}{\decibel} in simulation and \qty{5.6}{\decibel} in real-world environments. We provide audio samples at \url{https://freddyliu06.github.io/wireless_anc_website/}.
\end{abstract}


\section{Introduction}
\label{sec:intro}

Active noise control (ANC) has is widely deployed in modern hearables to suppressing environmental noise~\cite{shi2023active, integrationofanc}. However, conventional ANC systems rely on a closed-ear design with an error microphone at the user's ear canal to measure residual noise~\cite{anc_tutorial}, preventing deployment on emerging open-ear wearable devices such as smart glasses and VR headsets that leave the ear unoccluded. Recent research has demonstrated ANC on open-ear wearable devices using a neural network and only microphones on the wearable's frame~\cite{openearANC}.

Noise reduction in this setting nonetheless remains limited to low-frequency, predictable noise by the causality constraint of feedforward ANC~\cite{causality}. To cancel an arbitrary waveform, the reference microphones must lead the disturbance at the ear by at least the latency of the control path. When the reference microphones are placed along a wearable's frame only centimeters from the ear, the control path latency often exceeds the acoustic propagation time over that distance~\cite{xiaoopenfittingdelay}. Control must then rely on the temporal predictability of the noise waveform, and fails for temporally unpredictable noise such as crowd babble or footsteps. 

Recent research has explored using wireless reference microphones to tackle the causality constraint in ANC systems, either placing dedicated microphones near noise sources, such as a room's door or a noisy appliance~\cite{MUTE, WINC, wireless_coherence}, or incorporating microphones on ubiquitous devices~\cite{hu2026active}. By streaming the microphone signals wirelessly, these systems exploit the speed difference of electromagnetic and acoustic propagation to obtain additional lookahead. As a result, they extend cancellation to broadband, unpredictable noise. However, realizing this benefit on open-ear systems without an error microphone is non-trivial. Directly adding a wireless reference microphone as an additional channel to a filter prediction network, such as that in~\cite{openearANC}, recovers only a fraction of the available gain. 

The main challenge is that a wireless reference can be placed at arbitrary positions with varying relationships to the other reference microphones and the ear. Each placement shifts its delay to the ear by tens of samples. A network trained to directly output control filters~\cite{openearANC, yang2026transformerbasedendtoendcontrolfilter, yang2026directionpreservingactivenoisecontrol, GFANC} must produce, for each reference microphone, a filter whose timing reflects that microphone's position relative to the ear. For the frame microphones, the fixed hardware geometry means a single learned mapping generalizes across scenes. A freely placed wireless reference, however, requires the network to recover the scene-specific geometry and encode it with sub-sample timing accuracy. Because a mistimed filter adds noise rather than canceling it, we observe that a network trained over varying wireless placements hedges toward smooth, conservative filters that drop most of the wireless reference's benefit. This challenge does not exist with prior wireless-reference ANC systems, as the in-ear error microphone enables online adaptation to whatever geometry is present. 

In this paper, we present, to our knowledge, the first system to bring wireless reference lookahead to open-ear ANC. Building on the remote microphone technique~\cite{rmt1999, moreau2008virtualreview}, we decompose the problem into two subproblems: estimating the disturbance signal at the ear, and computing the filters that cancel it. Only estimating the ear needs to be learned, since given the ear signal, deriving the optimal control filter reduces to a classical Wiener solve~\cite{elliott2001signal}. The key observation is that these two subproblems place different requirements on the wireless reference. Control requires its lookahead, whereas estimation does not. The ear estimate is only used to compute the control filters over a buffered window with no causality constraint, and the frame microphones provide sufficient information for it. 

We therefore design a neural network to estimate the ear signal using the frame microphones only, and let a Wiener solve compute the control filters from this estimate and all reference signals, including the wireless reference. Since the wireless reference enters only through the solve, the learned model is placement-invariant by construction. The solve operates directly on the observed signals and therefore accounts for the wireless reference's placement exactly. Notably, this decomposition does not sacrifice joint optimization as the Wiener solve is differentiable with respect to the ear estimate. We show that the neural network can be trained end to end by backpropagating the noise-reduction error through the solve.

We evaluated our proposed method in simulation over thousands of rooms. We additionally extended the previous real-world system of~\cite{openearANC} with a wireless reference microphone prototype and evaluated in the real-world on a mannequin head. In both scenarios, we show that with a wireless reference, our proposed method consistently outperforms directly predicting control filters, achieving \qty{19.7}{\decibel} on white noise in simulation compared to \qty{10.0}{\decibel}, and achieving \qty{16.5}{\decibel} in real-world settings compared to \qty{10.9}{\decibel} at \qtyrange{100}{1000}{\hertz}.
\section{Method}
\label{sec:method}

\begin{figure}
    \centering
    \includegraphics[width=\linewidth]{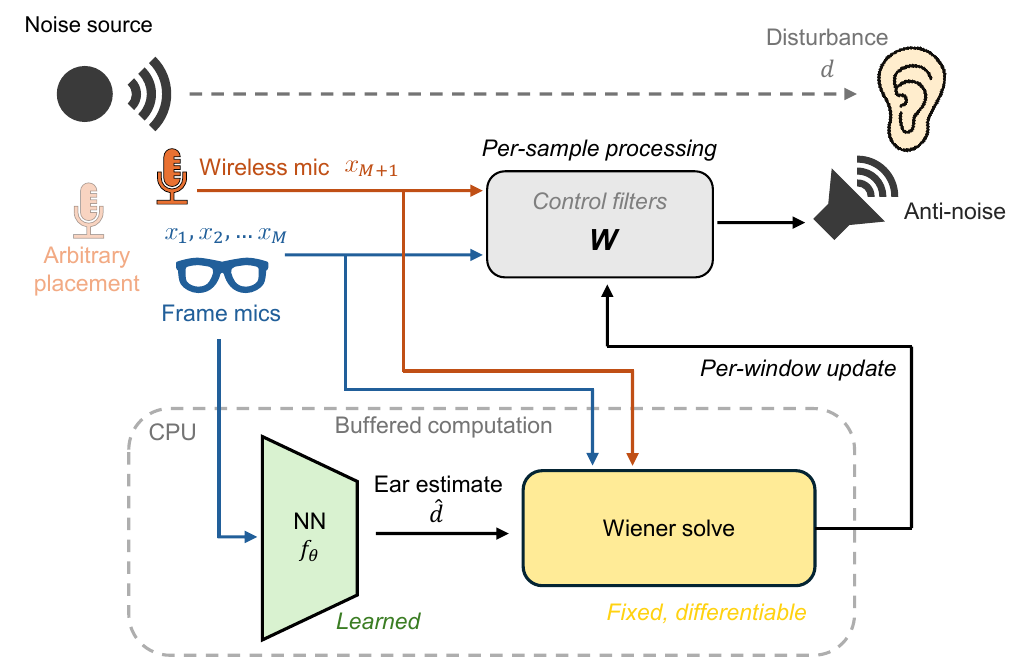}
    \caption{\textbf{System overview.} A neural network estimates the ear disturbance signal $\hat{d}$ using the fixed-geometry frame microphones alone. We then use a classical Wiener solve to compute the control filters $\mathbf{w}$ on every buffer from $\hat{d}$ and the reference signals. We train our neural network end to end by backpropagating the reduction error $e$ through the Wiener solve.}
    \label{fig:system-overview}
    \vspace{-10pt}
\end{figure}

Our method has two stages (Fig.~\ref{fig:system-overview}). First, a neural network estimates the ear disturbance signal $\hat{d}$ from the frame microphones over a buffered window (Sec.~\ref{subsec:earest}). Then, a causal Wiener solve computes the optimal control filters from $\hat{d}$ and reference microphone signals, including the wireless microphone (Sec.~\ref{subsec:wiener}). The solve is differentiable, so the entire system is trained end to end. We begin by explaining the optimal control formulation, as it defines the quantities our neural network estimator must produce.

\subsection{Causally Constrained Optimal Control}
\label{subsec:wiener}

Given the ear signal and reference microphone signals, the optimal causal control filters can be obtained from the multichannel Wiener filter~\cite{elliott2001signal}, which we define here. Let $d$ be the true disturbance signal at the ear, $x_1, x_2, ..., x_M$ be the frame reference microphone signals, and $x_{M+1}$ be the wireless reference signal. The secondary source plays the signal $\sum_{i=1}^{M+1} w_i * x_i$, where each $w_i$ is a \textit{causal} FIR filter of length $L_C$. Let $\hat{s}$ be the speaker-to-ear secondary path that is measured offline. The residual at the ear is therefore
\begin{equation}
    e = d - \hat{s} * \sum_{i=1}^{M+1} w_i * x_i = d - \sum_{i=1}^{M+1} w_i * r_i
    \label{eq:1}
\end{equation}
where $r_i = \hat{s} * x_i$ is defined as the filtered-reference signals. Stacking the $L_C$ taps of every channel's filter $w_i$ into $\mathbf{w} \in \mathbb{R}^{(M+1)L_C}$ and the $L_C$ most recent samples of every $r_i$ at time $n$ into $\mathbf{r}[n]$, we rewrite the residual error at time $n$ in vector form as $e[n] = d[n] - \mathbf{w}^\mathrm{T}\mathbf{r}[n]$. We define the cost function $J(\mathbf{w})$ to minimize the regularized mean squared residual $J(\mathbf{w}) = \mathcal{E}\{e^2[n]\} + \beta \mathbf{w}^\mathrm{T}\mathbf{w}$, where $\mathcal{E\{\cdot\}}$ is the expectation operator, and $\beta$ is the regularization factor. The optimal solution is the regularized multichannel Wiener filter \cite{elliott2001signal}, which is given by
\begin{equation}
    \mathbf{w}_\text{opt} = (\bm{\Upphi}_{\mathbf{rr}} + \beta \mathbf{I})^{-1} \bm{\upphi}_{\mathbf{r}d}
    \label{eq:wiener}
\end{equation}
where $\bm{\Upphi}_{\mathbf{rr}} {=} \mathcal{E}\{\mathbf{r}[n]\mathbf{r}^{\mathrm{T}}[n]\}$ is the autocorrelation matrix of the filtered-reference signals, $\mathbf{I}$ denotes the identity matrix, and $\bm{\upphi}_{\mathbf{r}d} = \mathcal{E}\{\mathbf{r}[n]d[n]\}$ is the cross-correlation vector between the filtered-reference signals and the primary noise. Because $\mathbf{r}[n]$ holds only past samples, \eqref{eq:wiener} is the causally constrained solution. In practice, $\bm{\Upphi}_\mathbf{rr}$ is an $(M{+}1)L_C \times (M{+}1)L_C$ matrix, so we never form it or its inverse in \eqref{eq:wiener}. Instead, since the matrix contains $L_C \times L_C$ Toeplitz blocks, the system is solved by conjugate gradient (CG)~\cite{chan1996conjugate}, which requires only applying $\bm{\Upphi}_{\mathbf{rr}}$ via FFT convolutions. Typically, the ear signal $d$ is measured with an in-ear error microphone.

\subsection{Virtual Ear Signal Estimation}
\label{subsec:earest}

Every term in \eqref{eq:wiener} is measurable at deployment except for $\bm{\upphi}_{\mathbf{r}d}$, which requires the ear signal $d$. Therefore, we design our neural network to only estimate the ear signal $\hat{d}$ over the buffer, which replaces $d$ in $\bm{\upphi}_{\mathbf{r}d}$ in the optimal solver. The remote microphone technique~\cite{rmt1999, moreau2008virtualreview, elliott2015modeling, jung2018headrest, jung2017combining} makes the same substitution with pre-measured observation filters, and a learned variant~\cite{transferable_virtual_sensing_icassp} only selects among pre-tuned filters. Here the filter weights are predicted by the network from the frame signals at every buffer, so no per-scene calibration is required. Two properties make this estimation problem easier than predicting the control filters directly.

First, it is free of the causality constraint. The predicted ear signal $\hat{d}$ only enters the controller through the correlation $\bm{\upphi}_{\mathbf{r}\hat{d}}$ accumulated over the buffer, so $\hat{d}[n]$ may depend on reference samples after $n$ in the buffer. We model the mapping from the frame reference microphones to the ear as a set of FIR filters $h_i$ with a non-causal margin of $D$ taps, since acoustic propagation is linear~\cite{roomacoustics}.
\begin{equation}
    \hat{d}[n] = \sum_{i=1}^{M} \sum_{k=-D}^{L_h - D - 1} h_i[k]\, x_i[n-k].
    \label{eq:dhat}
\end{equation}
Second, the estimate does not need the wireless reference. Its lookahead is valuable only to the causal control filter; for a non-causal estimate the frame microphones suffice. Excluding $x_{M+1}$ from the estimator makes the learned mapping invariant to the wireless microphone's placement.

We therefore train a neural network $f_\theta$ to output these filters, $\{h_i\}_{i=1}^{M} = f_\theta(x_1, \dots, x_M)$, and form $\hat{d}$ by \eqref{eq:dhat}. We use the architecture of~\cite{openearANC} (STFT-domain interchannel level and phase differences, a U-Net with an LSTM bottleneck, whose output spectrum is inverse transformed into one filter per channel) to predict $h_i$. Since convolutions are equivariant to shifts along frequency~\cite{shiftequivariant_interspeech}, we additionally append sinusoidal positional encodings (PE) of the absolute frequency bin as input channels and refine the output spectrum with a small transformer over the frequency axis before the iFFT.

\header{Training.} The network can be trained with a mean absolute error loss between the estimated and the true ear signal over the buffer,
\begin{equation}
    \mathcal{L}_{\text{ear}} = \frac{1}{N} \sum_{n=1}^{N} \big| \hat{d}[n] - d[n] \big|.
    \label{eq:l1}
\end{equation}
This loss does not involve the wireless reference, so the network can be pre-trained on recordings of the frame microphones paired with an in-ear measurement alone. When wireless recordings are available, we fine-tune end to end through the Wiener solve. Given $\hat{d}$, the solve \eqref{eq:wiener} yields $\mathbf{w}(\hat{d})$, which is applied to the references of the subsequent $N_a$-sample segment, and the loss is the resulting residual,
\begin{equation}
    \mathcal{L}_{\text{e2e}} = \frac{1}{N_a} \sum_{n=N+1}^{N+N_a} \Big| d[n] - \mathbf{w}(\hat{d})^\mathrm{T} \mathbf{r}[n] \Big|.
    \label{eq:e2e}
\end{equation}
Training end to end requires the gradient of \eqref{eq:e2e} with respect to $\hat{d}$, i.e.\ backpropagation through the solve \eqref{eq:wiener}. Instead of unrolling the iterations of the forward CG solve, we obtain the gradient by implicit differentiation, which costs only one additional linear solve. The matrix $\mathbf{A} = \bm{\Upphi}_{\mathbf{rr}} + \beta\mathbf{I}$ is symmetric positive definite and, being built from the references alone, is independent of $\theta$. Therefore, $\hat{d}$ reaches $\mathbf{w}$ through two linear maps, the correlation $\bm{\upphi}_{\mathbf{r}\hat{d}}$ and the solve $\mathbf{w} = \mathbf{A}^{-1}\bm{\upphi}_{\mathbf{r}\hat{d}}$. Backpropagation through a linear map multiplies the incoming gradient by the transpose of that map \cite{griewank2008evaluating}. For the solve, this gives
\begin{equation}
    \frac{\partial \mathcal{L}}{\partial \bm{\upphi}_{\mathbf{r}\hat{d}}} 
    = \mathbf{A}^{-\mathrm{T}} \frac{\partial \mathcal{L}}{\partial \mathbf{w}} 
    = \mathbf{A}^{-1}\frac{\partial \mathcal{L}}{\partial \mathbf{w}}
    \eqqcolon \mathbf{u}
\end{equation}
since $\mathbf{A}$ is symmetric, where $\partial \mathcal{L}/\partial \mathbf{w}$ is the ordinary gradient of \eqref{eq:e2e} with respect to the taps. Computing $\mathbf{u}$ therefore only requires one more CG solve with the same matrix $\mathbf{A}$. For the correlation $\bm{\upphi}_{\mathbf{r}\hat{d}}$, the transpose is a convolution, which gives
\begin{equation}
    \frac{\partial \mathcal{L}}{\partial \hat{d}[n]}
    = \frac{1}{N}\,\mathbf{r}^\mathrm{T}[n]\,\mathbf{u}
    = \frac{1}{N} \sum_{i=1}^{M+1} \sum_{k=0}^{L_C-1} u_i[k]\, r_i[n-k],
    \label{eq:implicit}
\end{equation}
where $u_i[k]$ denotes the $L_C$ values of $\mathbf{u}$ for channel $i$. The right-hand side of \eqref{eq:implicit} is a causal convolution of each filtered reference with $u_i$. Given $\partial\mathcal{L}/\partial\hat{d}$, the gradient with respect to $\theta$ follows from \eqref{eq:dhat} by ordinary backpropagation.

\subsection{Run-Time Operation}

At run time the system keeps a buffer of the past \qty{2}{\second} of every microphone signal and advances in hops of \qty{0.3}{\second}. On each hop the network outputs $h_i$ from the frame microphones, with $L_h = 2048$ where $D=32$ taps are non-causal, and forms $\hat{d}$ by \eqref{eq:dhat}. $\bm{\Upphi}_{\mathbf{rr}}$ and $\bm{\upphi}_{\mathbf{r}\hat{d}}$ are accumulated over the same buffer with the wireless microphone included among the references, and \eqref{eq:wiener} is solved for the control filters of length $L_C=2048$. The resulting filters are applied to future incoming reference samples until the next hop. The network and the solve run once per hop. We note that the \qty{0.3}{\second} hop interval is longer than the \qty{0.2}{\second} of \cite{openearANC}, since the additional Wiener solve adds roughly \qty{50}{\percent} to the update compute cost on an edge processor. The FIR filtering runs at the audio rate, and its per-sample cost is the same as \cite{openearANC}.

This asymmetry allows the two stages to use different microphone sets. The $\hat{d}$ estimator is not latency critical, so it uses all frame microphones for prediction. The real-time filtering runs every sample, so the set of references entering the solve, and hence the filtering, can be limited to a subset of the microphones to fit the per-sample budget.
\section{Simulation Results}
\label{sec:sim-results}

\begin{figure}
    \centering
    \includegraphics[width=3.39in]{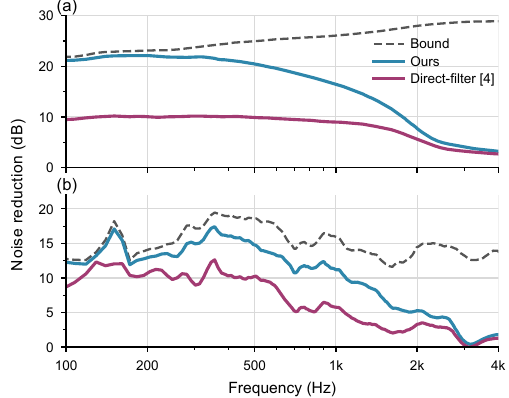}
    \caption{\textbf{Noise reduction performance over frequency} (a) on white noise in simulation and (b) in real-world experiments on a mannequin head, using a randomly placed wireless reference. We compare our method to the direct-filter method of \cite{openearANC}. We visualize the causal upper bounds of our system computed with the in-ear signal.}
    \label{fig:noise_red}
    \vspace{-10pt}
\end{figure}

\header{Experiment setup.} We generated scenes with the image-source method in pyroomacoustics~\cite{scheibler2018pyroomacoustics} at \qty{22.05}{\kilo\hertz}. Each scene drew an independent shoebox room ($L_x,L_y\!\sim\!\mathcal{U}(3.5,12)$\,\unit{\meter}, $L_z\!\sim\!\mathcal{U}(2.4,4.2)$\,\unit{\meter}, $\mathrm{RT}_{60}\!\sim\!\mathcal{U}(0.2,0.9)$\,\unit{\second}), a random head position and orientation, and a white-noise point source covering $360^\circ$ of azimuth, elevation $\mathcal{U}(-35^\circ,45^\circ)$, and distance $\mathcal{U}(1,6)$\,\unit{\meter}. The microphone layout followed the glasses prototype in~\cite{openearANC} with eight frame and two in-ear microphones, with the in-ear signals serving only as training and evaluation target. The wireless microphone was placed at a different random position in each scene, constrained to provide positive lookahead relative to the ear. The model never encountered a previously seen wireless position. The network estimated the ear signal from all eight frame microphones, while the solve and the real-time filtering used the four ipsilateral microphones and the wireless reference. We used a secondary path measured from a mannequin head wearing our glasses prototype to include ADC/DAC and any processing delay. We generated \qty{23760} training and \qty{2376} unseen test scenes of \qty{5}{\second} each.

We report the reduction in ear-signal power over the application segment integrated over \qtyrange{100}{1000}{\hertz} and \qtyrange{1}{2}{\kilo\hertz}. We compared against the \textit{causal bound}, \eqref{eq:wiener} solved on the same buffer with the true ear signal, and against the same network architecture (with PE and transformer) trained on the same data and training budget but designed to emit control filters directly (\textit{direct-filter}~\cite{openearANC}). Both used the same reference signals as our method for control. All three methods were also evaluated without the wireless microphone.

\header{Causal bounds.} Without the wireless reference, even the causal bound using the in-ear microphone reaches only $6.4$~dB mean noise reduction at \qtyrange{100}{1000}{\hertz} (Table~\ref{tab:sim}). White noise cannot be predicted, so the bound is set by lookahead alone. Adding the wireless reference for additional lookahead raises the bound to \qty{25.6}{\decibel} at \qtyrange{100}{1000}{\hertz} and \qty{27.9}{\decibel} at \qtyrange{1}{2}{\kilo\hertz}. The causal bound's performance at high frequencies in Fig.~\ref{fig:noise_red} is idealized and not attainable in practice. ANC on a worn device is effective mainly below \qtyrange{1}{2}{\kilo\hertz} even with an in-ear error microphone, as small timing errors in real deployments lead to larger phase errors at higher frequencies~\cite{anc_tutorial,elliott2001signal}.

\begin{table}[t]
\centering
\small
\setlength{\tabcolsep}{2.4pt}
\renewcommand{\arraystretch}{1.1}
\caption{Noise reduction (\unit{\decibel}, higher is better) on unseen simulated rooms, white noise, with and without a \textit{randomly} placed wireless reference. $\mathcal{L}_{\text{ear}}$ only: trained with \eqref{eq:l1} alone. Causal bound (gray): \eqref{eq:wiener} solved with the true ear signal, an oracle upper limit.}
\label{tab:sim}
\begin{tabular}{c cc cc}
\toprule
\multirow{2}{*}{Method} & \multicolumn{2}{c}{No wireless ref.} & \multicolumn{2}{c}{Wireless ref.} \\
\cmidrule(lr){2-3} \cmidrule(lr){4-5}
& 100--1000\,Hz & 1--2\,kHz & 100--1000\,Hz & 1--2\,kHz \\
\midrule
Direct-filter~\cite{openearANC} & 4.1 & 3.3 & 10.0 & 7.8 \\
Ours ($\mathcal{L}_{\text{ear}}$ only) & 5.9 & 4.6 & 19.1 & 11.5\\
Ours & \textbf{6.1} & \textbf{4.8} & \textbf{19.7} & \textbf{11.8} \\
\color{black!60}Causal bound & \color{black!60}6.4 & \color{black!60}6.4 & \color{black!60}25.6 & \color{black!60}27.9 \\
\bottomrule
\end{tabular}
\vspace{-10pt}
\end{table}

\begin{table}[t]
\centering
\small
\setlength{\tabcolsep}{8pt}
\renewcommand{\arraystretch}{1.1}
\caption{Noise reduction (\unit{\decibel}, \qtyrange{100}{1000}{\hertz}) with the wireless-to-ear lookahead set to $40\pm\Delta$ samples per scene. $\Delta$ = 0 gives the same delay in every scene, larger $\Delta$ increases the variation. Fixed obs. filter: a fixed observation filter replaces the neural network in the ear estimation stage. Causal bound (gray) as in Table~\ref{tab:sim}.}
\label{tab:leadvary}
\begin{tabular}{c cc cc}
\toprule
Method & $\Delta{=}0$ & $\Delta{=}10$ & $\Delta{=}30$ \\
\midrule
Direct-filter~\cite{openearANC} & 14.4 & 13.4 & 9.8 \\
Fixed obs. filter & 15.9 & 16.0 & 16.0\\
Ours                         & \textbf{19.6} & \textbf{19.5} & \textbf{19.3} \\
\color{black!60}Causal bound & \color{black!60}25.1 & \color{black!60}25.2 & \color{black!60}25.3 \\
\bottomrule
\end{tabular}
\vspace{-10pt}
\end{table}

\header{Noise reduction performance.} Fig.~\ref{fig:noise_red}(a) and Table~\ref{tab:sim} show that our method achieves mean \qty{19.7}{\decibel} reduction at \qtyrange{100}{1000}{\hertz}, almost doubling the \qty{10.0}{\decibel} reduction of the direct-filter network. Because our method makes no assumptions about the wireless reference's placement, it closes \qty{71}{\percent} of the gain the wireless reference adds to the causal bound. The direct-filter network recovers only \qty{31}{\percent}. Training end to end through the Wiener solve adds \qty{0.6}{\decibel} over the $\mathcal{L}_{ear}$ loss alone. Without the wireless reference our estimate already sits at the frame-only bound at low frequencies (\qty{6.1} vs. \qty{6.4}{\decibel}).

\header{Effect of wireless placement variability.} We tested robustness to wireless placement variability by controlling how much the wireless-to-ear delay varied across scenes (Table~\ref{tab:leadvary}). $\Delta$ represents the spread of the wireless lookahead. When the delay is fixed ($\Delta{=}0$), the direct-filter network recovers much of the wireless gain. As $\Delta$ grows, the direct-filter network must infer each scene's geometry with sub-sample accuracy. It hedges toward conservative filters and its performance degrades. Our method is nearly unaffected because the wireless reference enters only through the Wiener solve, which accounts for the actual geometry exactly. A classical fixed observation filter fit on all training scenes that replaces the neural network benefits from the solve but cannot adapt to scene-specific acoustics, falling below the learned estimator.

\header{High-frequency falloff.} Our method achieves noise reduction within $1$~dB of the wireless bound below 300~Hz, but performance falls off to around \qty{4}{\decibel} at \qty{4}{\kilo\hertz} (Fig.~\ref{fig:noise_red}(a)). Since the solve is exact given $d$, the gap is error in $\hat{d}$. In reverberant environments, the coherence between two points decays over short distances at high frequencies~\cite{roomacoustics, cook1955measurement}. For frame microphones \qtyrange{4.6}{12}{\centi\meter} away from the ear, this coherence reaches zero at around \qtyrange{1.4}{3.7}{\kilo\hertz}. Predicting the ear signal above this range requires room-specific modeling that a network generalizing across unseen rooms cannot provide. Consistent with this, our same network with the same weights achieves \qty{22.8}{\decibel} noise reduction over \qtyrange{2}{4}{\kilo\hertz} in simulation on anechoic versions of the test scenes.

\section{Real-World Experiment Results}
\label{sec:real-results}

\header{Experiment setup.} We followed the glasses prototype designed in~\cite{openearANC}, using six of its frame microphones, and extended it with a wireless microphone streamed over a commodity \qty{5.8}{\giga\hertz} analog FM link with a measured transmission latency of around \qty{20}{\micro\second}. The network estimated the ear signal using all six frame microphones, while the solve used the three ipsilateral microphones plus the wireless reference. We collected \qty{3.6}{\hour} of training data across two rooms on a mannequin head, playing six noise types (white, HVAC, bus engine, cafe, rain, and footsteps) from locations varying in azimuth, elevation, and distance from the head. The wireless microphone was placed at a different random position between the noise source and the head for each recording. We trained the network with a pre-measured secondary path on the mannequin head, and we trained using the end-to-end loss without pre-training on any other recordings. In total, we evaluated on \qty{1.8}{\hour} of audio in a separate unseen room, again randomly placing the noise source and wireless microphone. Noise reduction results are computed offline from recorded signals and the pre-measured secondary path as in \cite{openearANC}, which also covers real-time noise reduction.

\header{Noise reduction performance.} Table~\ref{tab:real} reports the \qtyrange{100}{1000}{\hertz} noise reduction at the mannequin's in-ear microphone, separated across white noise, predictable, and unpredictable noise. Across all noise types, our proposed method achieves a mean \qty{16.5}{\decibel} reduction with the wireless microphone, compared to \qty{10.9}{\decibel} for the direct-filter network. We note that the gain from the wireless reference is most significant where the causality argument predicts: only \qty{+2.8}{\decibel} on predictable noise, which a filter without lookahead can already anticipate, but \qty{+5.6}{\decibel} on unpredictable and \qty{+6.2}{\decibel} on white noise. Fig.~\ref{fig:noise_red}(b) shows the noise reduction over frequency. We attribute the high-frequency falloff observed here to the same reason given in Sec.~\ref{sec:sim-results}.

\begin{table}[t]
\centering
\small
\setlength{\tabcolsep}{3pt}
\renewcommand{\arraystretch}{1.1}
\caption{Real-room noise reduction (\unit{\decibel}, \qtyrange{100}{1000}{\hertz}) with and without a \textit{randomly} placed wireless reference. Mean over noises. Causal bound (gray) as in Table~\ref{tab:sim}. Pred.: HVAC noise, bus engine. Unpred.: cafe, rain, footsteps.}
\label{tab:real}
\begin{tabular}{c ccc ccc}
\toprule
\multirow{2}{*}{Method} & \multicolumn{3}{c}{No wireless ref.} & \multicolumn{3}{c}{Wireless ref.} \\
\cmidrule(lr){2-4} \cmidrule(lr){5-7}
& White & Pred. & Unpred. & White & Pred. & Unpred. \\
\midrule
Direct-filter~\cite{openearANC} & 3.9 & 14.1 & 8.3 & 7.3 & 14.3 & 9.8 \\
Ours                         & \textbf{4.9} & \textbf{16.8} & \textbf{10.7} & \textbf{11.1} & \textbf{19.6} & \textbf{16.3} \\
\color{black!60}Causal bound & \color{black!60}5.3 & \color{black!60}19.0 & \color{black!60}12.3 & \color{black!60}12.1 & \color{black!60}23.8 & \color{black!60}19.9 \\
\bottomrule
\end{tabular}
\vspace{-5pt}
\end{table}
\section{Conclusion}
We present a placement-invariant method for bringing the gains of wireless reference microphones to open-ear ANC systems. The Wiener solve increases the filter update interval, which may limit scenarios that need fast scene adaptation. Real-world performance falls below simulation, which we attribute to the noise floor of our analog FM link. Future work includes reducing this run-time overhead, improving the wireless link to minimize environmental interference, and exploring room-specific reverberation modeling to extend high-frequency performance.


\bibliographystyle{IEEEbib}
\bibliography{strings,refs}

\end{document}